\RequirePackage[T1]{fontenc}
\documentclass[letterpaper,journal]{IEEEtran}

\usepackage{amsmath,amsfonts,amssymb}
\usepackage{array}
\usepackage{booktabs}
\usepackage{multirow}
\usepackage{textcomp}
\usepackage{stfloats}
\usepackage{url}
\usepackage{graphicx}
\usepackage{cite}
\usepackage[table]{xcolor}
\usepackage[hidelinks]{hyperref}

\definecolor{oursrow}{HTML}{EFEFEF}

\newcommand{\systemname}{FM-RAG Fusion}

\ifdefined\AddToHook
\AddToHook{cmd/@makecol/before}{\ifnum\value{page}=1\relax\raggedbottom\fi}
\fi

\begin{document}

\title{\systemname: Globally Consistent Open-Vocabulary Hierarchical Spatial Memory for Online Robots}

\author{Zhenhao~Chen$^{1}$, Shuo~Yang$^{2}$, Dawei~Li$^{1,\dagger}$, and Hao~Xu$^{3,\dagger}$%
\thanks{$^{\dagger}$Corresponding authors: Dawei Li and Hao Xu.}%
\thanks{$^{1}$Zhenhao Chen and Dawei Li are with Beihang University. Emails: \texttt{zy2403503@buaa.edu.cn}, \texttt{david@buaa.edu.cn}.}%
\thanks{$^{2}$Shuo Yang is with Mondo Robotics. Email:\newline\texttt{shuo.yang@mondorobotics.com}.}%
\thanks{$^{3}$Hao Xu is with Nanjing University. Email: \texttt{xuhao3e8@nju.edu.cn}.}}

\markboth{}{}

\IEEEaftertitletext{%
  \vspace{-1.0\baselineskip}%
  \noindent\begin{minipage}{\textwidth}
    \centering
    \phantomsection\refstepcounter{figure}\label{fig:teaser}%
    \includegraphics[width=\textwidth]{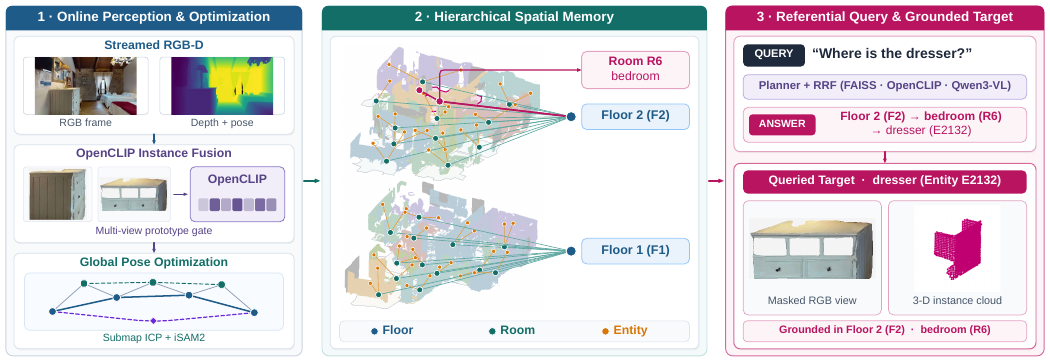}\\[4pt]
    \parbox{\textwidth}{\footnotesize Fig.~\thefigure.\hspace{1em}\textbf{Overview of \systemname{}.} Streamed RGB-D observations undergo multi-view OpenCLIP instance fusion and submap-anchored pose optimization to build a globally consistent hierarchical spatial memory for referential language queries. Separated floor cutaways show recorded room membership and representative entities; magenta links the queried dresser to its room, floor, and magnified target view.}
  \end{minipage}%
  \vspace{0.85\baselineskip}%
}

\maketitle

\begin{abstract}
Open-vocabulary perception lets robots name objects beyond fixed taxonomies, yet maintaining a persistent spatial memory online remains difficult: changing viewpoints rename the same object, detector masks omit structural boundaries, and loop closures shift mapped rooms. In this letter, we present \systemname{}, an online RGB-D system that builds a globally consistent open-vocabulary hierarchical spatial memory. Our key idea is to decouple semantic certainty from geometric reliability: multi-view masked-RGB OpenCLIP verification and incremental semantic clusters gate canonical instance integration, while pose-anchored depth submaps isolate unresolved observations and supply unsegmented surfaces for loop registration and floor-room partitioning. Pose updates refresh the floor-room-entity hierarchy and synchronize room functions and visual attributes for language queries. On drifted HM3DSem sequences, \systemname{} reduces mean trajectory ATE from 0.659~m to 0.134~m, raises Top-1 object accuracy from 30.00\% without backend optimization to 45.45\% (versus 8.03\% for HOV-SG), and lifts room-region recall from 67.17\% to 81.83\% over instance-only partitioning. On a 100-question localization benchmark, hierarchical and visual evidence raise complete supported answers from 30.00\% to 40.00\%, while asynchronous single-pass mapping cuts the frame cycle from 1178.81~ms in FM-Fusion to 272.44~ms. Code and protocols will be released as open source.
\end{abstract}

\section{Introduction}
\IEEEPARstart{O}{pen-vocabulary} perception enables robots to recognize objects beyond a task-specific detector taxonomy, yet persistent spatial memory requires more than accumulating detections. Different viewpoints often produce different names for the same object, whereas overlapping masks may belong to distinct objects. Odometry drift alters room membership, and unsegmented structural surfaces leave boundary gaps in instance-only maps. An online spatial memory must reconcile these observations while preserving grounded evidence for language queries (Fig.~\ref{fig:teaser}).

Three limitations motivate our approach. First, a closed-set label-likelihood matrix, as in FM-Fusion \cite{liu2024fmfusion}, restricts probabilistic fusion to a predefined vocabulary and cannot reconcile novel open-set synonyms. Second, instance-only maps miss walls and room dividers omitted by object detectors. Third, flat retrieval treats finding an entity, finding a functional room, and finding an entity inside a constrained room as identical searches, whereas they require distinct traversals of a loop-consistent hierarchy.

\begin{figure*}[!t]
\centering
\includegraphics[width=\textwidth]{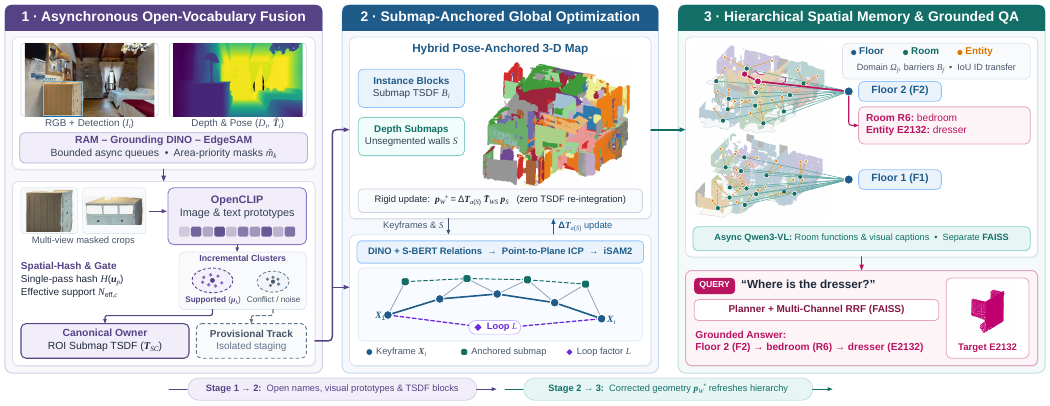}
\caption{System overview: masked-RGB OpenCLIP verification gates canonical instance integration, while instances and depth submaps support loop registration and iSAM2 optimization. Corrected geometry refreshes the floor-room-entity hierarchy, which Qwen3-VL enriches with room functions and visual attributes for retrieval. Feature and factor blocks are schematic; the map, hierarchy, and queried target come from the same optimized scene snapshot.}
\label{fig:pipeline}
\end{figure*}

\systemname{} couples multi-view visual verification, submap-anchored depth geometry, and a revision-consistent hierarchical memory (Fig.~\ref{fig:pipeline}). Multi-view OpenCLIP features verify geometric associations before canonical TSDF integration, while unresolved observations remain isolated in staging tracks. Pose-anchored depth submaps complement detected instances and deform rigidly with pose-graph optimization. Each hierarchy refresh recomputes room boundaries from corrected geometry while transferring stable room identities by overlap, keeping room functions, visual attributes, and entity membership synchronized for referenced answers.

The contributions of this letter are:
\begin{enumerate}
  \item A multi-view open-vocabulary fusion and merge method replacing fixed label-likelihood matrices with masked-RGB OpenCLIP verification, incremental semantic clusters, and effective support, achieving 45.45\% Top-1 object accuracy under drift versus 8.03\% for HOV-SG.
  \item An optimization-consistent floor-room hierarchy combining pose-anchored depth submaps with semantic structural barriers, reducing mean drifted ATE from 0.659~m to 0.134~m and raising room-region precision/recall from 72.81\%/67.17\% (instance-only) to 78.79\%/81.83\%.
  \item A revision-consistent hierarchical multimodal memory linking fused entities, functional room descriptions, and visual evidence to planner-guided traversals, reaching 59.41\% Sem@1 room classification and raising complete supported QA answers from 30.00\% to 40.00\%.
  \item An online asynchronous system combining EdgeSAM mask partitioning, single-pass spatial-hash TSDF lookup, ROI-cropped integration, and submap-block merging, cutting active-map query time from 447.45~ms to 146.78~ms and per-frame cycle time from 1178.81~ms in FM-Fusion to 272.44~ms (3.67~Hz).
\end{enumerate}

\section{Related Work}
\subsection{Open-Vocabulary Instance Mapping}
RAM, Grounding DINO, and promptable segmentation supply image tags, boxes, and masks \cite{zhang2023ram,liu2023groundingdino,kirillov2023sam,zhou2023edgesam,ren2024groundedsam}. ConceptFusion and ConceptGraphs associate open-set features or object nodes across views \cite{jatavallabhula2023conceptfusion,gu2023conceptgraphs}, whereas FM-Fusion maintains per-instance TSDF volumes with a fixed Bayesian label matrix \cite{liu2024fmfusion}. We retain volumetric instances but replace closed-set matrix updates with OpenCLIP-based \cite{radford2021clip,cherti2023openclip} verification of both incoming observations and instance merges.

Recognizing a tag in one frame differs from committing to a persistent 3-D identity \cite{gu2023conceptgraphs,liu2024fmfusion}. Our linguistic-role filter retains physical object and structure names rather than projecting detections onto evaluation classes, allowing visual evidence to maintain one object across varying grounded names. Because false geometric merges irreversibly corrupt accumulated TSDF surfaces, we enforce visual compatibility before canonical integration as well as before final owner merging.

\subsection{Scene Graphs and Long-Term Spatial Memory}
Hydra constructs and optimizes real-time hierarchical 3-D scene graphs \cite{hughes2022hydra}; HOV-SG attaches floor-, room-, and object-level open-vocabulary embeddings \cite{werby2024hovsg}, Clio forms task-driven open-set graphs online \cite{maggio2024clio}, and Open3DSG predicts open-vocabulary relations from point clouds \cite{koch2024open3dsg}. S-Graphs+ couples structural room planes with factor-graph SLAM \cite{bavle2023sgraphs}. Khronos tracks spatio-temporal geometric changes \cite{schmid2024khronos}, while DAAAM schedules batched localized captioning for a 4-D scene graph \cite{gorlo2025daaam}. In contrast, we target an online detector-driven volumetric map whose floor-room topology, room functions, and visual attributes remain synchronized with pose-corrected geometry.

Unsegmented depth and semantic instances play complementary roles in indoor hierarchy construction. Raw depth captures walls and dividers omitted by open-set detectors, whereas structural masks help bridge doorway/window gaps and member objects characterize room function. By anchoring both representations to the pose graph, we recompute room partitions from corrected geometry while transferring room IDs by overlap rather than freezing outdated boundaries.

\subsection{Loop Closure and Retrieval-Augmented Reasoning}
We combine Grounding DINO appearance descriptors and spatial-relation embeddings for loop proposals, depth-submap registration for geometric verification, and iSAM2 \cite{kaess2012isam2} for incremental pose optimization. While RAG \cite{lewis2020rag} grounds generation in external text, embodied spatial queries further require topological constraints. ReMEmbR, BBQ, and GraphEQA explore spatio-temporal memory retrieval, scene-graph grounding, and embodied QA \cite{anwar2024remembr,linok2024bbq,saxena2025grapheqa}; we evaluate ReMEmbR and BBQ under controlled shared-memory adaptations in Sec.~\ref{sec:eval}.

\section{System Overview}
Given streamed RGB images $I_t$, depth maps $D_t$, and odometry poses $\bar{\mathbf T}_t$, \systemname{} maintains optimized keyframe poses, volumetric instances, a floor-room hierarchy, and temporal events at a committed map revision. Bounded asynchronous queues drop superseded frames rather than blocking sensor intake. Qwen3-VL \cite{bai2025qwen3vl} enriches rooms and selected entity crops asynchronously at low rate during mapping, and downstream QA queries the committed memory. Instance TSDF blocks and depth submaps share pose-graph anchors, while modality-specific FAISS \cite{johnson2019faiss} indexes stay separated by encoder.

Image keyframes record global appearance, object relations, and anchored instance references, whereas depth submaps accumulate unsegmented surfaces under independent motion and extent triggers. Unsegmented walls thus constrain both loop registration and room segmentation. Pose-graph updates trigger hierarchy recomputation and invalidate stale membership-dependent descriptions so downstream stages always read a consistent revision.

\section{Open-Vocabulary Instance Mapping}
\subsection{Multi-View Open-Vocabulary Instance Fusion}
RAM \cite{zhang2023ram} supplies raw image tags to Grounding DINO \cite{liu2023groundingdino}, and EdgeSAM \cite{zhou2023edgesam} segments the grounded boxes \cite{ren2024groundedsam}. A linguistic-role filter removes scene-level and attribute words while preserving open-set physical names without remapping them to benchmark classes; confirmed labels are cached briefly as short-lived prompts.

\begin{figure*}[!t]
\centering
\includegraphics[width=\textwidth]{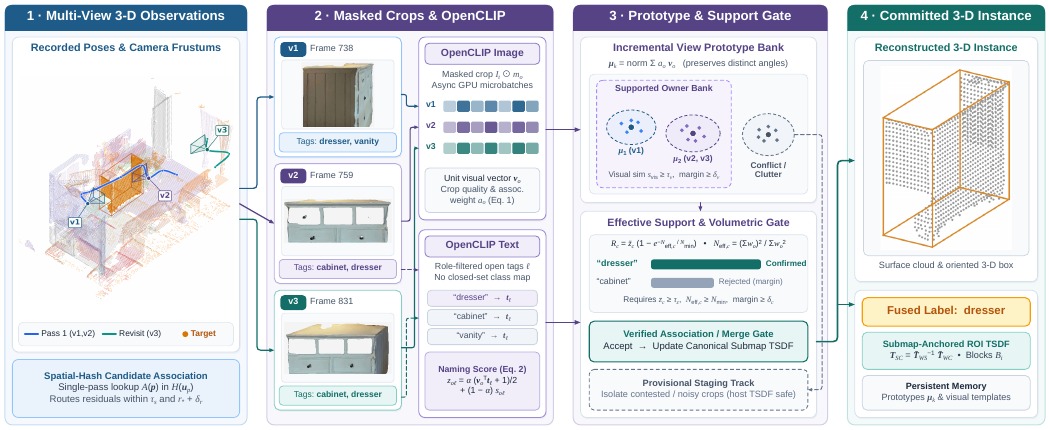}
\caption{Open-vocabulary instance fusion. Three viewpoints of one dresser yield masked-RGB crops encoded by OpenCLIP; view-compatible prototype matching and effective observation support verify the association before canonical TSDF integration, producing the reconstructed instance cloud, oriented box, and fused label. Feature strips, clusters, and support bars are schematic.}
\label{fig:open_fusion}
\end{figure*}

OpenCLIP \cite{radford2021clip,cherti2023openclip} encodes each masked RGB crop against a neutral background in asynchronous GPU microbatches. For observation $o$, its unit visual embedding and view-cluster prototype are
\begin{equation}
\begin{split}
\mathbf v_o&=\operatorname{norm}F_{\rm img}(\operatorname{crop}(I_t\odot m_o)),\\
\boldsymbol\mu_k&=\operatorname{norm}\sum_{o\in k}a_o\mathbf v_o
\end{split}
\label{eq:prototype}
\end{equation}
where $a_o$ combines crop quality and association reliability. Each owner maintains a bounded bank of direction-compatible prototypes and raw-view templates (Fig.~\ref{fig:open_fusion}), preventing distinct viewing angles from collapsing into a single mean vector.

Crop quality weights grounded confidence, mask area, and image centrality by $0.50/0.25/0.25$. Incremental clustering operates locally within active geometrically eligible owners rather than globally across the map. Each stored feature records its encoder, crop preprocessing, and precision so downstream visual queries apply the identical representation.

For grounded label $\ell$ with detector score $s_{o\ell}$, the OpenCLIP text encoder supplies $\mathbf t_\ell$, and per-observation naming scores
\begin{equation}
 z_{o\ell}=\alpha(\mathbf v_o^{\mathsf T}\mathbf t_\ell+1)/2+(1-\alpha)s_{o\ell}
\label{eq:label}
\end{equation}
with $\alpha=0.75$. The top-scoring label updates its nearest text cluster (visual/text cosine thresholds $\tau_{\rm vc},\tau_{\rm tc}=0.82,0.88$; bank limits $8/16$). We compute cluster confidence from weighted agreement and effective support:
\begin{align}
 \bar z_c&=\frac{\sum w_oz_o}{\sum w_o},\quad
 N_{\rm eff,c}=\frac{(\sum w_o)^2}{\sum w_o^2},\nonumber\\
 R_c&=\bar z_c(1-e^{-N_{\rm eff,c}/N_{\min}})
\label{eq:support}
\end{align}
where $w_o=\bar q_o\bar r_o\max(s_{\min},s_{o\ell})$ ($s_{\min}=0.25$), with $\bar q_o,\bar r_o$ clipped to $[0.05,1]$. Semantic confirmation requires $\bar z_c\geq\tau_z$, $N_{\rm eff,c}\geq N_{\min}$, and margin $\geq\delta_c$ ($\tau_z=0.55$, $N_{\min}=1.25$, $\delta_c=0.05$) with hysteresis; the highest-weight observed phrase in the winning cluster becomes the fused label without any closed-set likelihood matrix.

Effective support $N_{\rm eff,c}$ prevents a single high-confidence frame from dominating confirmation, while synonymous open-set tags consolidate into one text cluster rather than fragmenting identity. OpenCLIP thus ranks observed detector labels rather than hallucinating unconstrained words.

Two visual gates protect TSDF geometry. First, contested or rescue updates to a canonical owner require geometric overlap plus OpenCLIP visual similarity $s_{\rm vis}\geq\tau_v$ with margin $\geq\delta_v$ ($\tau_v=0.70$, $\delta_v=0.03$), whereas unambiguous primary matches integrate directly and unmatched detections enter bounded provisional tracks. Second, instance merges require directional voxel coverage, semantic compatibility, visual similarity $\geq\tau_m$ ($\tau_m=0.75$), and no same-frame co-detection conflict. Separating provisional geometry prevents foreground objects resting on or inside larger structures from corrupting the host TSDF, while allowing geometrically consistent tracking across temporary naming noise.

\subsection{Observation Quality and Submap-Anchored Geometry}
We decouple geometric reliability from semantic confirmation. Each observation records valid-depth ratio, point count, truncation, centrality, and detector score, and anchors its reference to the originating submap rather than a shifting global centroid. Inspired by submap-based SDF mapping \cite{reijgwart2020voxgraph}, accepted masks integrate into submap-local TSDF blocks via
\begin{equation}
 \mathbf T_{SC}=\bar{\mathbf T}_{WS}^{-1}\bar{\mathbf T}_{WC}
\label{eq:local-integration}
\end{equation}
where $S$ denotes the depth submap active at capture time and $C$ the source camera frame, preserved across delayed asynchronous verification. Each global instance maintains a list of submap-anchored TSDF blocks that deform rigidly with pose-graph updates.

\subsection{Online Asynchronous Pipeline and Volumetric Acceleration}
Bounded asynchronous producer-consumer queues decouple front-end perception, microbatched OpenCLIP \cite{cherti2023openclip} verification, volumetric mapping, loop optimization, and low-rate VLM \cite{bai2025qwen3vl} enrichment across concurrent workers, dropping superseded frames under backpressure rather than stalling sensor intake. In the front end, replacing SAM ViT-H \cite{kirillov2023sam} with EdgeSAM \cite{zhou2023edgesam} removes the main segmentation bottleneck. Sorting the $K$ frame masks by ascending pixel area ($|m_1|\le\dots\le|m_K|$) yields mutually exclusive regions before back-projection,
\begin{equation}
\tilde m_k = m_k \setminus \bigcup_{j<k}\tilde m_j,
\label{eq:mask-partition}
\end{equation}
preventing broad structural masks from absorbing foreground objects.

Three volumetric optimizations further accelerate mapping over FM-Fusion \cite{liu2024fmfusion}. First, instead of $\mathcal{O}(N_{\rm target}P)$ per-instance TSDF scans over $P$ scan points, each submap block caches its world volume-unit cells \cite{niessner2013voxelhashing} across pose revisions to maintain an inverted spatial hash $\mathcal{H}:\mathbb{Z}^3\to 2^{\mathcal{I}}$. A single $\mathcal{O}(P)$ pass evaluates submap-local TSDF residuals $r_i(\mathbf p)=\min_{b\in\mathcal{B}_i}|\phi_{i,b}(\mathbf T_{WS_b}^{-1}\mathbf p)|$ in cell $\mathbf u_p=\lfloor(\mathbf p-\tfrac{1}{2}\ell_v\mathbf 1)/L_u\rfloor$ and routes $\mathbf p$ to at most $K_o=2$ owners within $\delta_r=0.05$ of $r_\star=\min_{j\in\mathcal{H}(\mathbf u_p)}r_j(\mathbf p)$:
\begin{equation}
\mathcal{A}(\mathbf p)=\{i\in\mathcal{H}(\mathbf u_p)\mid r_i(\mathbf p)<\tau_s,\, r_i(\mathbf p)\le r_\star+\delta_r\}_{1:K_o}.
\label{eq:spatial-hash}
\end{equation}
Second, each accepted mask crops its padded bounding-box ROI $[u_0,u_1]\times[v_0,v_1]$ in $\mathcal{O}(1)$ with shifted intrinsics $(c_x-u_0,c_y-v_0)$ rather than scanning and integrating full-frame depth buffers. Third, when instances merge, the target absorbs the source's submap blocks $\mathcal{B}_j$ and cached surfaces in $\mathcal{O}(|\mathcal{B}_j|)$ without re-integrating historical depth frames.

\subsection{Adaptive Keyframes and Spatial Relations}
Camera motion, elapsed time, and active-instance changes trigger image keyframes storing anchored references, Grounding DINO global features, and spatial relations. Scale-normalized distance, vertical offset, and bounding-box overlap form view-invariant relation phrases encoded by Sentence-BERT (\texttt{all-MiniLM-L6-v2}) \cite{reimers2019sbert} for loop retrieval, kept separate from OpenCLIP and Qwen embeddings. Depth submaps close under independent motion, spatial-extent, and point-budget triggers.

\section{Semantic-Geometric Loop Closure and Global Optimization}
\subsection{Reliability-Weighted Candidate Retrieval}
We score loop candidates by combining normalized Grounding DINO appearance similarity $s_d$ and S-BERT relation similarity $s_r$ as $S(q,c)=\omega_ds_d+\omega_rs_r$, where query relation support scales $\omega_r$; if a modality is absent, its term contributes zero without per-candidate renormalization. After excluding temporal neighbors and clustering nearby keyframes, top candidates advance to geometric verification; descriptor similarity alone never inserts a factor.

\subsection{Frozen Local Maps and Geometric Verification}
Processed depth frames accumulate into downsampled submaps (capped at 12,000 points) independently of instance masks. Adjacent sealed submaps supply odometry-refinement factors, while retrieved revisits supply loop candidates. Point-to-plane ICP \cite{chen1992pointplane} estimates relative transforms in raw submap coordinates ($0.25$~m correspondence radius) and accepts matches passing support, fitness ($\ge 0.50$), residual ($\le 0.09$~m), and initial-deviation ($\le 1.0$~m, $10^\circ$) gates.

Spatially balanced point-to-plane Jacobians approximate Fisher information for accepted registrations, yielding residual-scaled, bounded covariances in the factor frame. Each submap stores its frozen local cloud, raw pose $\bar{\mathbf T}_{WS}$, and keyframe anchor $a(S)$. After optimization, downstream room segmentation transforms cached submap points rigidly via
\begin{equation}
 \mathbf p_W^\star=\Delta\mathbf T_{a(S)}\bar{\mathbf T}_{WS}\mathbf p_S
\label{eq:submap-correction}
\end{equation}
maintaining global geometric consistency without storing or re-fusing raw depth streams, while keeping loop verification strictly causal.

\subsection{Pose Graph and Anchored Instance Geometry}
We optimize keyframe poses $\mathbf X_i$ incrementally with iSAM2 \cite{kaess2012isam2}:
\begin{equation}
\begin{split}
\min_{\mathcal X}\ \|r_p\|^2 &+ \sum_{\mathcal O}\|r_o\|^2\\
&+ \sum_{\mathcal L}\rho_l(\|r_l\|^2) + \sum_{\mathcal S}\rho_s(\|r_s\|^2)
\end{split}
\label{eq:graph}
\end{equation}
where covariance-weighted residuals cover the prior $r_p$, odometry $\mathcal O$, Huber-robust verified loops $\mathcal L$, and adjacent-submap constraints $\mathcal S$. Instance anchors follow their associated keyframes without introducing map-derived pseudo-factors that would reinforce drift.

\subsection{Post-Optimization Committed Instance State}
Applying $\Delta\mathbf T_i=\mathbf X_i^\star\bar{\mathbf T}_i^{-1}$ to each instance's submap-block anchors updates its composite surface cloud, bounding box, floor support, and active projection geometry in one step. Inter-submap drift is thus corrected without historical TSDF re-integration, and pose updates are never misclassified as dynamic object motion.

\section{Hierarchical Change-Aware Spatial Memory}
\subsection{Direct-Only Temporal Evidence and Revisit Consistency}
Only observations that are directly detected and associated update temporal hit windows; projected map priors never count as fresh detections. Persistent hit/miss windows under loop-corrected visibility classify instances as kept, appeared, disappeared, or reappeared, preserving history across alias merges and logging confirmed changes into revisioned memory.

\subsection{Floor-Room-Entity Hierarchy}
Because floor and carpet masks occasionally leak onto lower walls, we extract horizontal connected components with upward-consistent normals and score independent XY support cells to form elevation hypotheses, ordered from bottom to top (F1--FN) across multi-story scenes.

Within each floor band $f$, pose-corrected submap BEV support $A_f$ and eligible instance support $A_f^{\rm inst}$ define the room domain $\Omega_f$ and joint barrier map $\mathcal B_f$:
\begin{align}
\Omega_f&=\operatorname{Morph}(A_f\cup A_f^{\rm inst})\label{eq:domain}\\
\mathcal B_f&=\operatorname{Morph}\bigl(\operatorname{Joint}(V_f^{\rm low},V_f^{\rm high})\cup S_f^{\rm struct}\bigr)
\label{eq:barrier}
\end{align}
where $V_f^{\rm low}$ and $V_f^{\rm high}$ denote lower and upper vertical-occupancy slices and $S_f^{\rm struct}$ denotes narrow wall, door, and window footprints. Joint slice extraction preserves partial walls while suppressing interior furniture except where protected by structural evidence.

\begin{figure*}[!t]
\centering
\includegraphics[width=\textwidth]{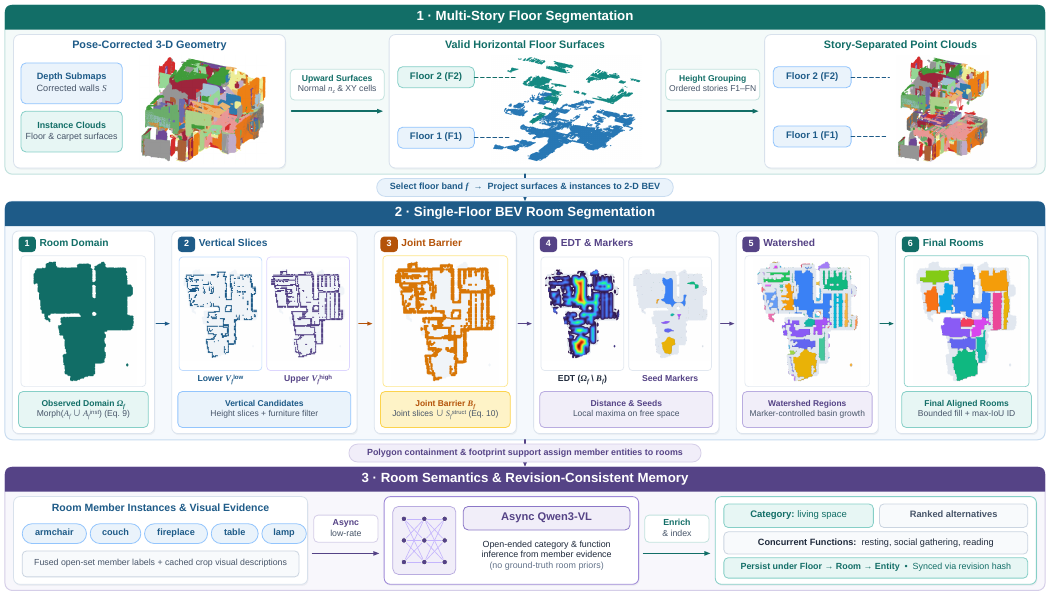}
\caption{Floor-room construction. Optimized submap and floor-surface evidence establish story elevations, after which one floor's observed domain, vertical slices, joint barriers, distance-transform markers, watershed regions, and IoU identity transfer produce the room hierarchy enriched by Qwen3-VL. Story heights are separated for display; the classification branch is schematic.}
\label{fig:qualitative}
\end{figure*}

Distance-transform maxima on $\Omega_f\setminus\mathcal B_f$ seed marker-controlled watershed, followed by bounded separator recovery so shared walls are not absorbed into a single room (Fig.~\ref{fig:qualitative}). Each refresh replaces the partition from latest geometry while transferring prior room IDs by maximum IoU overlap.

We assign entities to floors before rooms using polygon containment, falling back to footprint coverage ($>60\%$ support with a 20-point best-second margin) and centroid proximity. Periodic, floor-exit, post-loop, and shutdown triggers refresh the hierarchy. Qwen3-VL \cite{bai2025qwen3vl} infers each room's open-ended category and functional description from member labels and visual attributes, storing concurrent functions separately from ranked category alternatives and invalidating stale descriptions via revision hashes.

Functional descriptions let queries such as ``a place to rest'' match a suitable room without requiring exact category wording, while compositional queries traverse room-to-entity or entity-to-room links and explicitly report unmet constraints when only a broader match exists.

\subsection{Authoritative Scene Graph and RAG Synchronization}
A transactional store maintains floor-room-entity topology, fused names, aliases, 3-D bounds, relations, temporal states, room functions, visual descriptions, and OpenCLIP templates, keyed by stable UIDs and monotonic revisions. High-quality masked crops receive asynchronous Qwen3-VL visual captions, and content/model hashes trigger incremental re-indexing.

Separate FAISS \cite{johnson2019faiss} indexes store \texttt{all-MiniLM} \cite{reimers2019sbert} loop relations, OpenCLIP visual/phrase features, and Qwen3-VL \cite{bai2025qwen3vl} text embeddings so incompatible vector spaces are never mixed directly. A query planner selects among four graph traversals (entity, room, room-then-entity, and entity-then-parent-room) and fuses channel ranks via reciprocal rank fusion $S(o)=\sum_{m:o\in L_m}w_m/(k_{\rm RRF}+\operatorname{rank}_m(o))$, returning grounded UIDs, metric coordinates, and explicit qualification whenever room constraints remain uncertain.

\section{Experimental Evaluation}\label{sec:eval}
\setlength{\abovecaptionskip}{3pt}
\setlength{\belowcaptionskip}{3pt}
\setlength{\dbltextfloatsep}{8pt plus 2pt minus 2pt}
\setlength{\textfloatsep}{6pt plus 2pt minus 2pt}
\setlength{\floatsep}{5pt plus 2pt minus 2pt}
\setlength{\intextsep}{5pt plus 2pt minus 2pt}
\begin{figure*}[!t]
\centering
\includegraphics[width=\textwidth]{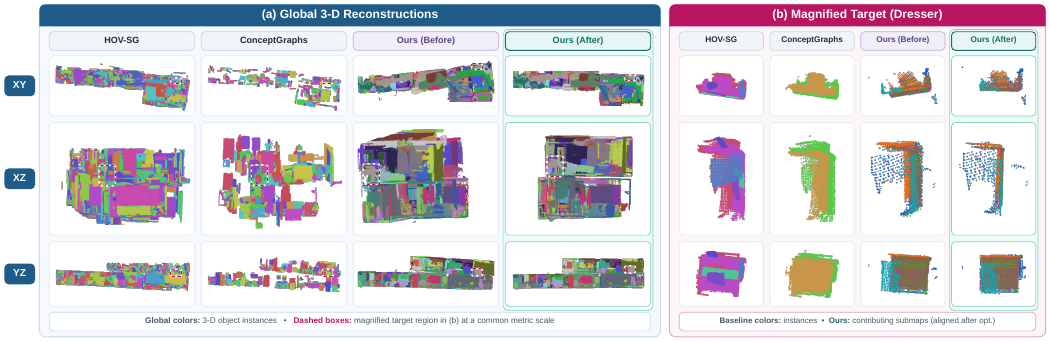}
\caption{Qualitative reconstructions on a drifted HM3DSem sequence comparing baselines and \systemname{} before and after global pose optimization across orthogonal projections at a common metric scale.}
\label{fig:backend-comparison}
\end{figure*}

\subsection{Datasets and Protocol}
We first evaluate semantic and instance mapping on 46 held-out 3RScan scenes \cite{wald20193rscan} (2,799 RGB-D frames) using shared frozen detections and reference poses; baselines marked with $\dagger$ use 64-D label-feature adaptations on the same masks.

We evaluate hierarchical mapping and open-vocabulary object semantics on eight HM3DSem walks \cite{werby2024hovsg,yadav2023hm3dsem} containing 15 annotated floors and 125 regions. All online methods receive every tenth source frame under asynchronous playback. Floor and region geometry are evaluated across all eight scenes, whereas room classification reports seven formal scenes (101 regions) separately from the 24-region development scene. Ground-truth room types never enter mapping or classification prompts.

Downstream localization QA is evaluated on 100 questions across 14 HM3D scenes \cite{ramakrishnan2021hm3d} covering entities, functional rooms, and floor-room constraints over shared frozen memories. Finally, we benchmark per-module runtime on a complete 1,124-frame HM3D RGB-D sequence on a single NVIDIA RTX 5080 GPU. Best and second-best results in Tables~\ref{tab:compact-mapping}--\ref{tab:compact-qa_external} are shown in \textbf{bold} and \underline{underlined} text, respectively.

\subsection{Instance and Hierarchical Mapping}
\begin{table}[tbp]
\caption{Semantic and instance mapping on 3RScan (\%)}
\label{tab:compact-mapping}
\centering
\footnotesize
\setlength{\tabcolsep}{4.5pt}
\begin{tabular}{@{}lrrrrr@{}}
\toprule
Method & mAcc$\uparrow$ & mIoU$\uparrow$ & P$\uparrow$ & R$\uparrow$ & PQ$\uparrow$ \\
\midrule
ConceptFusion$^\dagger$ & \underline{6.22} & 3.72 & -- & -- & -- \\
ConceptGraphs$^\dagger$ & 6.11 & \underline{4.02} & \textbf{7.18} & 2.08 & 2.06 \\
FM-Fusion & 4.60 & 3.29 & 6.80 & \underline{3.55} & \underline{2.79} \\
\rowcolor{oursrow}[0pt][0pt]\systemname{} (Ours) & \textbf{7.54} & \textbf{5.16} & \underline{6.86} & \textbf{4.69} & \textbf{3.45} \\
\bottomrule
\end{tabular}
\end{table}

Table~\ref{tab:compact-mapping} reports 3RScan NYU40 semantic (mAcc, mIoU excluding label~0) and 3-D instance metrics ($\text{IoU}\geq0.5$) within 0.10~m point correspondence without post-hoc alignment. Semantic-only ConceptFusion omits object instances; \systemname{} outperforms FM-Fusion \cite{liu2024fmfusion} across all semantic and instance metrics and achieves the highest overall mAcc (7.54\%), mIoU (5.16\%), recall (4.69\%), and PQ (3.45\%).

\begin{table}[tbp]
\caption{Floor and region segmentation on HM3DSem (\%)}
\label{tab:compact-rooms}
\centering
\footnotesize
\setlength{\tabcolsep}{4pt}
\begin{tabular}{@{}lrrr@{}}
\toprule
Method & Floor Acc.$\uparrow$ & Region P$\uparrow$ & Region R$\uparrow$ \\
\midrule
HOV-SG & \textbf{100.00} & \textbf{85.17} & \textbf{83.56} \\
Ours (instance-only) & \underline{87.50} & 72.81 & 67.17 \\
\rowcolor{oursrow}[0pt][0pt]\systemname{} (Ours) & \underline{87.50} & \underline{78.79} & \underline{81.83} \\
\bottomrule
\end{tabular}
\end{table}

Table~\ref{tab:compact-rooms} evaluates floor accuracy (0.5~m height tolerance; count mismatches score zero) and Hydra-style best-overlap region precision and recall \cite{hughes2022hydra,werby2024hovsg}. Adding pose-anchored unsegmented depth submaps to semantic barriers improves region precision from 72.81\% to 78.79\% and recall from 67.17\% to 81.83\% over our instance-only variant on the same maps. Offline HOV-SG remains higher because missing one floor in a two-story walk merges vertical regions in our online run.

\subsection{Room and Object Semantics}
\begin{table}[!htbp]
\caption{Room semantics on annotated regions (\%)}
\label{tab:compact-types}
\centering
\footnotesize
\setlength{\tabcolsep}{4pt}
\begin{tabular}{@{}lrrr@{}}
\toprule
Method & Exact$\uparrow$ & Sem@1$\uparrow$ & Sem@5$\uparrow$ \\
\midrule
HOV-SG views & \textbf{50.50} & 50.50 & \underline{70.30} \\
Ours (labels only) & \underline{46.53} & 53.47 & 69.31 \\
Ours (labels + visual) & \underline{46.53} & \underline{54.46} & 69.31 \\
\rowcolor{oursrow}[0pt][0pt]\systemname{} (Ours) & \underline{46.53} & \textbf{59.41} & \textbf{75.25} \\
\bottomrule
\end{tabular}
\end{table}

Following HOV-SG \cite{werby2024hovsg}, all room classifiers in Table~\ref{tab:compact-types} receive identical ground-truth region boundaries without ground-truth object or room labels. Using Qwen3-VL-4B \cite{bai2025qwen3vl} for generation and Qwen3-VL-Embedding-2B to rank 15 evaluation room types, combining member labels, visual descriptions, and open-ended functional text raises Sem@1 to 59.41\% and Sem@5 to 75.25\%, while view-embedding HOV-SG retains higher exact accuracy.

\begin{table}[!htbp]
\caption{Object-level semantics on HM3DSem (\%)}
\label{tab:compact-objects}
\centering\footnotesize
\setlength{\tabcolsep}{3.0pt}
\begin{tabular}{@{}lrrrr@{}}
\toprule
Method & Top-1$\uparrow$ & Top-5$\uparrow$ & Top-25$\uparrow$ & AUC$\uparrow$ \\
\midrule
HOV-SG (Ref.) & 10.02 & 30.29 & \underline{62.33} & \textbf{95.51} \\
HOV-SG (D) & 8.03 & 26.46 & 55.66 & 93.51 \\
\midrule
ConceptGraphs (Ref.) & 7.91 & 29.20 & 59.15 & \underline{94.22} \\
ConceptGraphs (D) & 3.79 & 20.45 & 46.97 & 89.23 \\
\midrule
\systemname{} (D, w/o Backend) & \underline{30.00} & \underline{44.00} & 58.00 & 90.47 \\
\rowcolor{oursrow}[0pt][0pt]\systemname{} (D) & \textbf{45.45} & \textbf{54.55} & \textbf{65.91} & 91.90 \\
\bottomrule
\end{tabular}
\par\vspace{2pt}
\parbox{.95\columnwidth}{\footnotesize Ref.\ uses dataset poses; D uses shared drifted inputs. w/o Backend disables all pose-graph optimization (using raw drifted odometry).}
\end{table}

Table~\ref{tab:compact-objects} compares 1,624-category object retrieval over Hungarian-matched instances (2~cm directional overlap $>0.5$) under reference dataset poses (Ref.) and shared cumulative odometry drift (D; Sec.~\ref{sec:pose-drift-backend}). Using consistent fp16 OpenCLIP \cite{cherti2023openclip} visual and text prototypes, \systemname{} reaches 30.00\% Top-1 accuracy under drift without backend optimization, and enabling global submap optimization raises Top-1/Top-5/Top-25 to 45.45\%/54.55\%/65.91\% (91.90\% AUC), outperforming HOV-SG (8.03\%) and ConceptGraphs (3.79\%).

\subsection{Backend Optimization}\label{sec:pose-drift-backend}
\begin{table}[!htbp]
\caption{Backend trajectory optimization on drifted HM3DSem}
\label{tab:compact-loops}
\centering\footnotesize
\setlength{\tabcolsep}{4.5pt}
\begin{tabular}{@{}lrrr@{}}
\toprule
 & ATE & RMSE $z$ & RPE \\
Configuration & (m)$\downarrow$ & (m)$\downarrow$ & (cm)$\downarrow$ \\
\midrule
ORB-SLAM3 (RGB-D)$^\dagger$ \cite{campos2021orbslam3} & 7.103 & -- & 3.25 \\
\midrule
Drifted Odometry (Input) & 0.659 & 0.345 & 1.26 \\
Open3D Multiway \cite{choi2015robust} & 0.315 & 0.156 & \textbf{1.15} \\
SALAD \cite{izquierdo2024salad} + Submap iSAM2 & \textbf{0.110} & \underline{0.084} & 1.38 \\
\systemname{} (w/o Loop) & 0.471 & 0.163 & \underline{1.21} \\
\rowcolor{oursrow}[0pt][0pt]\systemname{} (Full) & \underline{0.134} & \textbf{0.080} & 1.35 \\
\bottomrule
\end{tabular}
\par\vspace{2pt}
\parbox{.96\columnwidth}{\footnotesize ATE/RPE (RMSE) and $z$-axis RMSE averaged over full sequences. $^\dagger$Pure RGB-D SLAM without odometry prior.}
\end{table}

While Table~\ref{tab:compact-objects} verifies backend optimization for instance semantic retrieval, Table~\ref{tab:compact-loops} directly evaluates trajectory errors across two full HM3DSem sequences under synthetic odometry drift (2\% scale error, 0.005~m/m and $0.1^\circ$/m biases, and 0.005~m/$\sqrt{\mathrm m}$ and $0.2^\circ$/$\sqrt{\mathrm m}$ random walks). Pure RGB-D ORB-SLAM3 \cite{campos2021orbslam3} suffers multi-map resets on low-texture walls (7.103~m ATE). Relative to raw Drifted Odometry (i.e., w/o Backend in Table~\ref{tab:compact-objects}), adjacent-submap iSAM2 without revisit loops (\systemname{} w/o Loop) lowers ATE from 0.659~m to 0.471~m and $z$-axis RMSE from 0.345~m to 0.163~m, while adding Grounding DINO and S-BERT loops (\systemname{} Full) reaches 0.134~m ATE (0.127~m vs.\ 0.133~m for SALAD \cite{izquierdo2024salad} on the larger sequence) and the lowest $z$-axis RMSE (0.080~m) for floor slicing, outperforming Open3D multiway registration \cite{choi2015robust} (0.315~m ATE, 0.156~m RMSE $z$) without an extra place-recognition model (Fig.~\ref{fig:backend-comparison}).

\subsection{Spatial QA and Processing Time}
\begin{table}[!htbp]
\caption{Spatial QA ablation}
\label{tab:compact-qa_ablation}
\centering\footnotesize
\begin{tabular}{@{}ccrrr@{}}
\toprule
H & V & Complete (\%)$\uparrow$ & Relaxed (\%) & Time (s)$\downarrow$ \\
\midrule
0 & 0 & 30.00 & 3.00 & \underline{4.24} \\
1 & 0 & \underline{36.00} & 3.00 & \textbf{4.21} \\
0 & 1 & 31.00 & 4.00 & 5.45 \\
\rowcolor{oursrow}[0pt][0pt]1 & 1 & \textbf{40.00} & 4.00 & 5.26 \\
\bottomrule
\end{tabular}
\end{table}

Table~\ref{tab:compact-qa_ablation} ablates hierarchical traversal guidance (H) and direct visual descriptions (V) over 100 localization questions using Qwen3-VL-4B and fp16 OpenCLIP. Combining both raises complete constraint-satisfying answers from 30.00\% to 40.00\%; reported time is the mean query latency.

\begin{table}[!htbp]
\caption{Localization evidence support}
\label{tab:compact-qa_external}
\centering\footnotesize
\setlength{\tabcolsep}{3.5pt}
\begin{tabular}{@{}lrr|rr@{}}
\toprule
Method & \multicolumn{2}{c|}{Questions} & \multicolumn{2}{c@{}}{Support (\%)$\uparrow$} \\
\textit{Retrieval object} & Candidate & Target & Candidate & Target \\
\midrule
ReMEmbR & 100 & -- & \underline{25.00} & -- \\
BBQ & -- & 60 & -- & \underline{18.33} \\
\rowcolor{oursrow}[0pt][0pt]\systemname{} & 100 & 60 & \textbf{44.00} & \textbf{50.00} \\
\bottomrule
\end{tabular}
\end{table}

Table~\ref{tab:compact-qa_external} compares question-level candidate support (100 questions) and verified 3-D entity target support (60-question entity subset) against controlled adaptations of ReMEmbR \cite{anwar2024remembr} and BBQ \cite{linok2024bbq} sharing the same scene memories and language model; dashes mark unevaluated splits. \systemname{} reaches 44.00\% candidate and 50.00\% target support.

\begin{table}[!htbp]
\caption{Per-module processing times on HM3D (ms)}
\label{tab:compact-runtime}
\centering
\footnotesize
\setlength{\tabcolsep}{3pt}
\begin{tabular}{@{}llrrrr@{}}
\toprule
 & & \multicolumn{2}{c}{FM-Fusion} & \multicolumn{2}{c}{\systemname{}} \\
\cmidrule(lr){3-4}\cmidrule(l){5-6}
Stage & Operation & Base & Scal. & Base & Scal. \\
\midrule
\multirow{4}{*}{\shortstack[l]{Found.\\Models}} & RAM & \textbf{34.95} & -- & 41.86 & -- \\
 & Grounding DINO & \textbf{138.75} & -- & 181.15 & -- \\
 & SAM / EdgeSAM & 668.94 & -- & \textbf{12.49} & -- \\
 & OpenCLIP batch & -- & -- & 70.66 & -- \\
\midrule
\multirow{5}{*}{Mapping} & Mask partition & -- & -- & 7.44 & -- \\
 & Map query / proj. & 447.45 & -- & \textbf{146.78} & -- \\
 & Data association & \textbf{2.88} & \textbf{0.61} & 5.91 & 0.88 \\
 & Integration / defer & 15.85 & 3.38 & \textbf{5.72} & \textbf{0.86} \\
 & Async.\ verification & -- & -- & 9.38 & 1.60 \\
\midrule
Total & Pipeline cycle & 1178.81 & -- & \textbf{272.44} & -- \\
\bottomrule
\end{tabular}
\end{table}

Table~\ref{tab:compact-runtime} compares per-module execution time (Base, in ms) and per-observation cost (Scal., in ms/obs; ``--'' if inapplicable or absent) against original FM-Fusion \cite{liu2024fmfusion} on the same 856 matched frames of the 1,124-frame sequence. Concurrent GPU execution with OpenCLIP and global descriptor extraction slightly increases RAM and Grounding DINO latency, whereas replacing SAM ViT-H \cite{kirillov2023sam} with EdgeSAM \cite{zhou2023edgesam} cuts segmentation from 668.94~ms to 12.49~ms, single-pass spatial-hash lookup reduces active-map query time from 447.45~ms to 146.78~ms, and ROI-cropped integration lowers instance fusion from 15.85~ms to 5.72~ms. Overall, our asynchronous pipeline reduces the effective per-frame cycle (inverse online mapper completion throughput, excluding final export) from 1178.81~ms (0.85~Hz) in sequential FM-Fusion to 272.44~ms (3.67~Hz).

\section{Conclusion}
We presented \systemname{}, an online RGB-D framework uniting multi-view OpenCLIP instance fusion, submap-anchored loop optimization and floor-room segmentation, and revision-consistent hierarchical RAG memory. Experiments show substantial gains in drifted open-vocabulary object accuracy, joint depth-instance room recall, localization QA support, and per-frame runtime over FM-Fusion. Remaining limitations include exact room-label mismatches under open-ended generation, missed detections on sparse views, and higher local keyframe RPE at loop closures. Future work will evaluate online dynamic-object reasoning in changing multi-session environments.

\bibliographystyle{IEEEtran}
\bibliography{references}
\end{document}